\documentclass[preprint,12pt]{elsarticle}
\usepackage[T1]{fontenc}
\usepackage[utf8]{inputenc}
\usepackage{amsmath,amssymb}
\usepackage{array}
\usepackage{enumitem}
\usepackage{xcolor}
\usepackage{url}
\graphicspath{{figures/}}
\setlist{nosep,leftmargin=*}
\newif\ifverify \verifytrue

\newsavebox\fitcaptionbox
\newlength\figmaxheight
\newcommand{\fitcaption}[1]{\def\fitcaptiontext{#1}
  \sbox\fitcaptionbox{\parbox{\textwidth}{\footnotesize\hspace*{\parindent}Figure 0: #1}}
  \setlength\figmaxheight{\dimexpr\textheight-\ht\fitcaptionbox-\dp\fitcaptionbox
    -\abovecaptionskip-\belowcaptionskip-2\baselineskip\relax}}
\DeclareUnicodeCharacter{2212}{\ensuremath{-}}
\DeclareUnicodeCharacter{2264}{\ensuremath{\le}}
\DeclareUnicodeCharacter{2265}{\ensuremath{\ge}}
\DeclareUnicodeCharacter{00D7}{\ensuremath{\times}}
\DeclareUnicodeCharacter{00B1}{\ensuremath{\pm}}
\DeclareUnicodeCharacter{0394}{\ensuremath{\Delta}}
\DeclareUnicodeCharacter{03B1}{\ensuremath{\alpha}}
\DeclareUnicodeCharacter{03B2}{\ensuremath{\beta}}
\DeclareUnicodeCharacter{03B3}{\ensuremath{\gamma}}
\DeclareUnicodeCharacter{03B4}{\ensuremath{\delta}}
\DeclareUnicodeCharacter{03B8}{\ensuremath{\theta}}
\DeclareUnicodeCharacter{03BA}{\ensuremath{\kappa}}
\DeclareUnicodeCharacter{03BB}{\ensuremath{\lambda}}
\DeclareUnicodeCharacter{03C1}{\ensuremath{\rho}}
\DeclareUnicodeCharacter{03C4}{\ensuremath{\tau}}
\journal{Epilepsy \& Behavior Reports}

\begin{document}

\begin{frontmatter}

\title{The statistics of an abstaining seizure advisory system: chance levels and a Monte Carlo test for false reassurance}

\author[aff1]{Motahareh Abbasi}
\author[aff2]{Hamed Panjeh\corref{cor1}}
\ead{panjeh@usp.br}
\author[aff3]{Paulo Lísias Salomão}
\author[aff4]{Antonio Carlos Endrigo}
\cortext[cor1]{Corresponding author. ORCID 0009-0005-3990-4415}
\affiliation[aff1]{op={},organization={Universidade de São Paulo, P. O. Box 66318, 05315-970, São Paulo, SP, Brazil}}
\affiliation[aff2]{op={},organization={Department of Computer Science, IME-USP, University of São Paulo, R. do Matão, 1010 - Butantã, São Paulo (SP), 05508-090, Brazil}}
\affiliation[aff3]{op={},organization={HL7 Brasil Advisory Board Member, Brazil}}
\affiliation[aff4]{op={},organization={President of the Digital Health Committee (CSD) of the Brazilian Medical Association (AMB), Brazil}}

\begin{abstract}
\textit{Objective:} A seizure advisory shows high risk (a warning), low risk or, if it abstains, unknown. Patients act on ``low risk'', yet only warning sensitivity has a chance level.

\textit{Methods:} Each lead seizure (none ended in the hour before) is classified by the advisory's state 5 min before onset. The \emph{reassurance improvement over chance} (RIoC) is the share of time in low risk minus the share of seizures beginning there; a Monte Carlo test shifts each patient's advisory circularly against the seizure times. Advisories differing only in when they abstain were applied to 22 CHB-MIT cases (scalp electroencephalography, EEG; 66 test lead seizures), the main analysis pre-specified.

\textit{Results:} With simulated advisories independent of the seizures, type-I error was 2.1–3.2\%. On CHB-MIT, in warning 54\% of the time, warned seizures exceeded chance by 0.18 (0.21 by Snyder's pre-specified level; $p$ = 0.002) and RIoC was +0.19 to +0.21 ($p$ = 0.001). The rest is post hoc. Leaving out the hour after each seizure (16\% of the time), effects were +0.23 to +0.25 ($p$ ≤ 0.0003), and two seizure-history advisories were at chance (pre-specified: −0.22 and +0.21). A clock gave about half the warning effect; shifts also within sixths of each record left +0.13 to +0.16 ($p$ ≤ 0.002).

\textit{Conclusion:} False reassurance can be tested against chance if chance respects the lead-seizure rule. A rejection shows coupling with the seizure times, which that rule, a trend along the record or seizure clustering can produce without EEG: studies need baselines without EEG.
\end{abstract}


\end{frontmatter}

\section{Introduction}

Seizure prediction research long asked whether seizures can be predicted better than chance~[\citenum{mormann2007etal}] and, since the first prospective trial's three-light advisory~[\citenum{cook2013etal}], how a forecast should be used and judged~[\citenum{kuhlmann2018betal},\citenum{andrzejak2026etal}]. Its statistics were built for two states: the chance sensitivity of a warning light~[\citenum{snyder2008etal}] and surrogates that randomize the seizure times~[\citenum{andrzejak2003etal},\citenum{andrzejak2009etal}] or the predictor's time course~[\citenum{andrzejak2026etal},\citenum{kreuz2004etal}].

The low-risk state has been measured but not tested: studies report the share of seizures in low-risk time~[\citenum{karoly2017etal},\citenum{kuhlmann2018aetal}] or their relative risk in pro-ictal against low-risk states~[\citenum{proix2021etal}], and Mader et al.~[\citenum{mader2014etal}] tested a two-state predictor's \emph{true negatives} per prediction point. None gives a chance level, or a valid test, for seizures in low risk when a device may also say ``I don't know''.

Patients act on low risk, to drive, swim or skip rescue medication; a seizure during it is a \emph{false reassurance}. For a two-state device it is one minus sensitivity, up to warnings that lapse before onset; once a device may abstain, the two separate, and every state needs a chance level.

This paper makes three contributions:

\begin{enumerate}
\item \textbf{A per-seizure definition of false reassurance for three states, with its test.} Each lead seizure is classified at its decision window; the \emph{reassurance improvement over chance} (RIoC) is tested by pooled circular shifts, which must be confined to the \emph{eligible} time when a counted seizure can begin (found post hoc).
\item \textbf{A correction of how a classical formula is used.} Snyder et al's chance sensitivity has an exact classical form~[\citenum{hall1988}], which their published formula approximates.
\item \textbf{An identity for two-state devices} linking RIoC to the warnings' improvement over chance, $\mathrm{IoC}_{W}$, and their lapses.
\end{enumerate}

We illustrate them on two public scalp-EEG databases, beside baselines without EEG; the main analysis was fixed in advance, the eligible-time correction and the baselines are post hoc.

\section{Methods}

\subsection{Three-state advisories and decision classes}

An advisory emits one state per 30-s window: a warning (W), low risk (R) or ``I don't know'' (U). A warning is triggered when a risk score exceeds a threshold $\theta_{W}$ and stays lit for $\tau_{w}$ after the last trigger; outside it, low risk is shown when the score is below a threshold $\theta_{R}$. Following Snyder et al.~[\citenum{snyder2008etal}], a seizure is judged at its \textbf{decision window}, the window containing onset − $\tau_{w0}$, where $\tau_{w0}$ = 5 min is the intervention time (Winterhalder et al.'s~[\citenum{winterhalder2003etal}] seizure prediction horizon). The seizure is:

\begin{itemize}
\item \textbf{warned}, if the advisory is W at the decision window and stays W continuously through onset;
\item \textbf{lapsed}, if the warning lit at the decision window ends before onset;
\item \textbf{falsely reassured}, if it is R at the decision window;
\item \textbf{abstained}, if it is U at the decision window.
\end{itemize}

Only \textbf{lead seizures} are counted: those with no seizure ending in the preceding 60 min, 66 of the 116 seizures in the CHB-MIT test parts. For a patient with N usable lead seizures (decision and onset windows in the record) and time shares $\rho_{W}$, $\rho_{R}$ and $\rho_{U}$, $S_{W}$, the false-reassurance rate FRR, $A_{U}$ and L are the shares of its seizures warned, falsely reassured, abstained on and lapsed (Figure 1(a)).

\begin{figure}[htbp]
\centering
\fitcaption{\textbf{Judging a three-state seizure advisory.} (a) A stylized timeline in warning (W), low risk (R) and ``I don't know'' (U); triangles mark triggers above $\theta_{W}$, and each lead seizure is classified at its decision window, $\tau_{w0}$ = 5 min before onset. (b) The test part of CHB-MIT case chb08: the 30 models' mean risk, the running thresholds $\theta_{W}$ and $\theta_{R}$ and, dotted, the lead seizures. (c) The four advisories of section 2.7 over the same hours.}
\includegraphics[width=\textwidth,height=\figmaxheight,keepaspectratio]{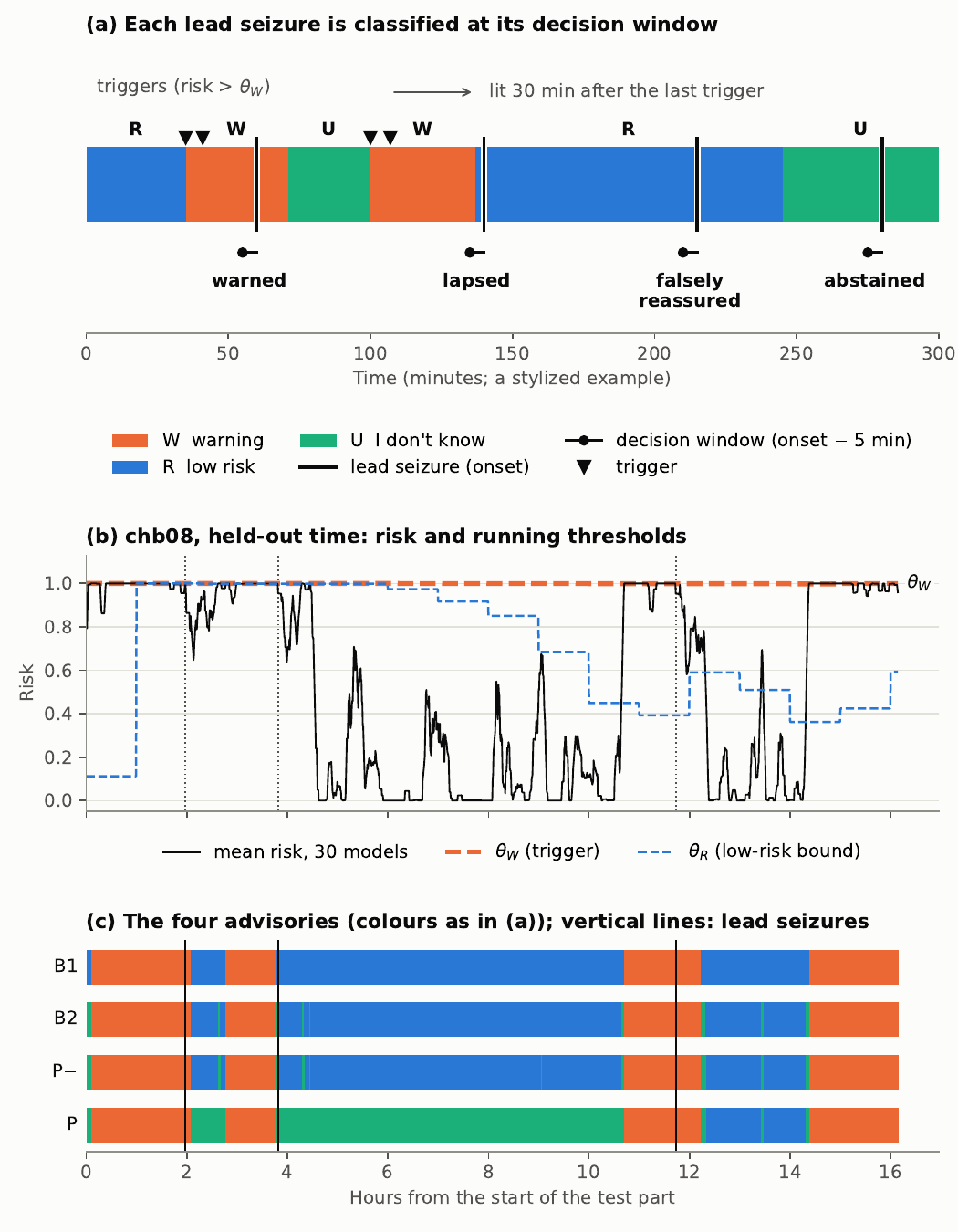}
\caption{\fitcaptiontext}
\label{fig1}
\end{figure}

\subsection{Chance levels}

\textbf{The chance device.} A device independent of the seizure times, with the same time shares, places a decision window in R with probability $\rho_{R}$ if its timeline is stationary or the seizures fall uniformly in time, and if a counted seizure can fall anywhere, which the lead rule prevents (section 2.4). Hence the \textbf{reassurance improvement over chance}, $\mathrm{RIoC} = \rho_R - \mathrm{FRR}$, the \textbf{reliability of low risk}, $1 - \mathrm{FRR}/\rho_R$, and the \textbf{abstention concentration}, $A_U/\rho_U$.

\textbf{Snyder's chance sensitivity, and its exact form.} Snyder et al.~[\citenum{snyder2008etal}] model a chance device as Poisson triggers at the rate $\lambda = -\ln(1 - \rho_W)/\tau_w$, each lighting the warning for $\tau_{w}$, extended by a retrigger. With $a = \lambda\tau_{w0}$ and $b = \lambda(\tau_w - \tau_{w0})$, a seizure at time 0 is warned if the light is lit throughout $[-\tau_{w0}, 0]$, with probability (section S4)

\begin{equation}
S_{\mathrm{nc}} = (1 - e^{-b}) + e^{-b}(1 - e^{-a} - a e^{-a}) = 1 - e^{-(a+b)}(1 + a).
\label{eq1}
\end{equation}

This classical coverage probability~[\citenum{hall1988}] holds for $\tau_{w0}$ ≤ $\tau_{w}$; Snyder et al's formula overestimates it by up to 0.057, at this study's setting by at most 0.0009. The improvement over chance of warnings is $\mathrm{IoC}_W = S_W - S_{\mathrm{nc}}$.

\textbf{The shift's chance level.} The circular shift has its own chance level, $S_{\mathrm{shift}}$, the share of windows from which a seizure would be warned; the test's p-value refers to it, as does $\mathrm{IoC}_{W}$ here unless Snyder's level is named.

\textbf{Two-state devices.} Without a U state, $\mathrm{FRR} = 1 - S_W - L$ and $\rho_R = 1 - \rho_W$, and

\begin{equation}
\begin{split}\mathrm{RIoC} &= \rho_R - \mathrm{FRR} = S_W - \rho_W + L = \mathrm{IoC}_W + (L - L_{\mathrm{chance}}),\\ L_{\mathrm{chance}} &= \rho_W - S_{\mathrm{nc}}.\end{split}
\label{eq2}
\end{equation}

It is exact for any chance device; for a three-state device RIoC measures what $\mathrm{IoC}_{W}$ cannot.

\subsection{A Monte Carlo test against chance}

\textbf{For each patient,} the advisory timeline is shifted circularly by $B = 1000$ random offsets against the fixed seizure times, each lead seizure reclassified at its shifted decision window. One-sided p-values (fewer false reassurances, more warned or abstained seizures than chance) count ties toward the null, so the floor, 1/1001, is written 0.001. The shifts keep the advisory's dwell structure and the seizures' clustering. \textbf{Pooled over patients,} independent per-patient null draws are summed, each patient weighted by its lead seizures; naive binomial tests treat seizures as independent. \textbf{Its conditions.} The null (every rotation equally likely) holds for a stationary advisory on a wrapped timeline or for seizures uniform in time; the data depart from it across recording gaps, at the start of a test part and after each seizure (section 2.4). P's gate unlocks on the real test seizures, so its p-values are descriptive only.

\subsection{The lead rule and eligible time}

\textbf{Ineligible windows.} No lead seizure can begin during a seizure or within the lead gap, 60 min, of a seizure's end, so a window is \emph{ineligible} if an onset $\tau_{w0}$ later would fall there: after each seizure, from just after its own decision window to 55 min after its end. All other windows form the \emph{eligible time}. \textbf{Chance and test on eligible time.} Each chance level becomes a share of the eligible windows, and the pooled shift test runs on the circle of eligible windows left when the ineligible ones are cut out; a window's class is still read on the full timeline.

\textbf{What it corrects, and what it does not.} By spreading decision windows over the ineligible windows too, the pre-specified null biases the chance level of any advisory whose state depends on the time since a seizure: up for a state shown more often just after a seizure, down for one shown less often. The correction removes this bias, not two other couplings without EEG: seizures that cluster beyond the lead gap, and a trend along the record shared by the advisory and the seizure rate (section 2.8).

\subsection{Simulation}

E1–E3 used synthetic 20-day records with Poisson or clustered seizures to test validity (E1, with null advisories of random W/R/U segments), power (E2) and identity (2) (E3); E4 and E5 checked equation (1) and the gate (sections S2–S4). Post hoc (Table S1), E6 benchmarked the test in data-matched cohorts against seizure-time surrogates (STS)~[\citenum{andrzejak2003etal}], STS with a random offset~[\citenum{feldwischdrentrup2011etal}], alarm-time surrogates (ATS), Mader's binomial over time points~[\citenum{mader2014etal}] and the naive binomial; E7 checked it on the study's own advisories; and E8, designed before it was run, on eligible time, with an advisory independent of the seizures, a \emph{history window} in warning from 1 h to 4 h after each seizure and a \emph{post-ictal window} in warning for the 3 h after it (section S5).

\subsection{Data, features and models}

\begin{table}[htbp]
\setlength\belowcaptionskip{6pt}
\caption{The two public databases and the parts used; lead seizures in brackets, seizure types abbreviated as in the text.}
\label{tab1}
\centering
\scriptsize
\setlength\tabcolsep{2.0pt}
\begin{tabular}{>{\raggedright\arraybackslash}p{76.5pt}>{\raggedright\arraybackslash}p{45.5pt}>{\raggedright\arraybackslash}p{36.5pt}>{\raggedright\arraybackslash}p{20.3pt}>{\raggedright\arraybackslash}p{36.5pt}>{\raggedright\arraybackslash}p{40.0pt}>{\raggedright\arraybackslash}p{41.6pt}>{\raggedright\arraybackslash}p{36.5pt}>{\raggedright\arraybackslash}p{20.3pt}}
\hline
Dataset & Recording & Patients (cases) & EEG (h) & Seizures (lead) & Seizure types & Lead seizures, training~/ test & Seizures in test parts & Test time (h) \\
\hline
CHB-MIT, all (population~model) & scalp EEG & 22 (23) & 961.6 & 182 (120) & not recorded & — & — & — \\
CHB-MIT, patient-specific models & scalp EEG & 21 (22) & 940.6 & 179 (117) & not recorded & 51~/ 66 & 116 (66) & 516.5 \\
Siena, patient-specific models & scalp video-EEG & 7 (7) & 78.9 & 32 (31) & IAS 18 (18); WIAS 4 (4); FBTC 10 (9) & 12~/ 19 & 20 (19) & 53.3 \\
\hline
\end{tabular}
\end{table}

\textbf{Data.} CHB-MIT~[\citenum{shoeb2009}--\citenum{guttag2010}] holds scalp EEG of 22 paediatric inpatients with intractable seizures; Siena~[\citenum{detti2020etal},\citenum{detti2020}] holds scalp video-EEG of 14 adults (Table 1), with focal onset seizures with impaired awareness (IAS) or without (WIAS), and focal to bilateral tonic-clonic seizures (FBTC). Each 30-s window gave 90 log relative band powers on 18 bipolar channels (section S2). \textbf{Models and test parts.} Each risk model is an ensemble of $M = 30$ gradient-boosted classifiers trained on Bayesian-bootstrap weights~[\citenum{rubin1981}]. The population model failed the pre-declared check (section 3.2), so patient-specific models, the pre-declared fallback, were trained on each case's recording up to the end of its first third of lead seizures and tested on the rest~[\citenum{mormann2007etal}]. Every test part thus starts at a seizure's end, and its first hour uses the training part's thresholds, from in-sample risks (section S2).

\subsection{The four advisories}

All four advisories share one warning, with the 30 models' mean risk as the score and $\tau_{w}$ = 30 min. Outside it:

\begin{itemize}
\item \textbf{B1 (two-state):} always R.
\item \textbf{B2 (medium-risk band):} R if the mean risk is below $\theta_{R}$, otherwise U: abstention by \emph{magnitude}.
\item \textbf{P− (disagreement):} R if at least 90\% of the 30 models put the risk below $\theta_{R}$, otherwise U: abstention by \emph{disagreement}.
\item \textbf{P (earned reassurance):} P− with a per-patient gate that unlocks low risk once earned; exploratory (section S3, Table S2, figure S1).
\end{itemize}

At the \emph{main operating point}, fixed in advance, $\theta_{W}$ and $\theta_{R}$ are the 75th percentile and the median of the patient's own mean risk over its past test hours, recomputed hourly.

\subsection{Baselines without EEG, and other post-hoc analyses}

All are post hoc, with 20,000 shifts per case. Two \textbf{seizure-history advisories} warn, the first for h after the end of each seizure, the second from 1 h to 1 h + h after it, with h matching B1's time in warning (section S2). \textbf{Clocks} know only the position in the test part: the \emph{warning clock} warns at its start for as long as B1 is in warning there, the \emph{low-risk clocks} show low risk at its end for as long as B2, or P−, does, each compared with its EEG advisory by an exact McNemar test. \textbf{Block-confined shifts} rotate each of 2, 3, 4 or 6 equal blocks of a test part against its own seizures, so that a trend acts only within a block. \textbf{Wider definitions} count every seizure, or any low risk from onset − H to onset − $\tau_{w0}$, for a horizon H of 15, 30 or 60 min, against the share of windows of which the same is true.

\subsection{What was fixed in advance, and what was added later}

\textbf{Fixed in advance:} the statistics, the lead rule, the decision window, the advisories and the shift test, in a study plan committed to the project's version history (which readers cannot inspect) on 10 November 2026 at 23:08 (UTC−3), before the CHB-MIT features and results existed; the main comparison, P− against B2 at matched time in low risk, before any seizure-based result. A pre-declared Bayesian-bootstrap p-value was withdrawn after it was computed, as degenerate. \textbf{Added later, post hoc,} on 12, 16 and 22 November (Table S1): E6 to E8, $\mathrm{IoC}_{W}$ against the shift null, the reliability (a planned metric, first computed then) and sections 2.4 and 2.8. Sections 3.3 to 3.6 are post hoc throughout; each post-hoc addition to sections 3.1, 3.2 and 3.7 is marked.

\section{Results}

\subsection{Simulation}

\textbf{Validity (E1).} The circular-shift test's type-I error stayed at 2.1–3.2\% in every condition (figure 2). The naive tests were inflated, for false reassurance only with clustering and a slowly changing advisory, and for warnings even without clustering (up to 10.2\% with clustering; section S2). The Monte Carlo test cost no power where the naive test is valid (E2), and identity (2) and equation (1) held (E3, E4; figure S2).

\begin{figure}[htbp]
\centering
\fitcaption{\textbf{The Monte Carlo test against chance, in simulation} (E1, 2,000 synthetic patients per condition; E2, 1,000 per signal strength). Type-I error of the circular shift and the naive binomial for false reassurance (a) and warnings (b), with Poisson (pois.) or clustered (clus.) seizures, dwell times of 0.5, 2 and 6 h and 95\% intervals; dashed line, nominal 5\%. (c) Power against the share of seizures whose preceding hour was set to warning or ``I don't know''; the two tests coincide.}
\includegraphics[width=\textwidth,height=\figmaxheight,keepaspectratio]{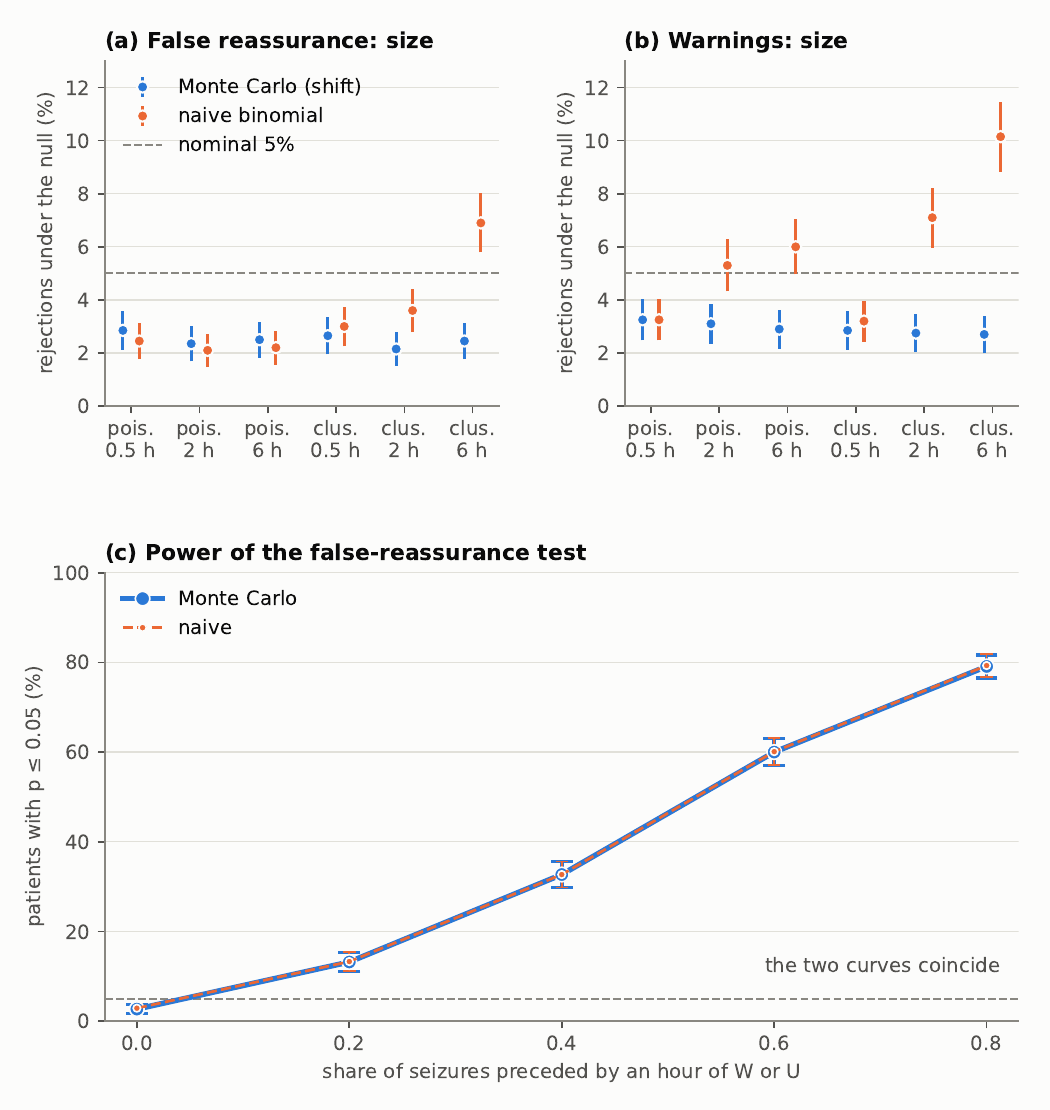}
\caption{\fitcaptiontext}
\label{fig2}
\end{figure}

\textbf{The benchmark (E6, post hoc).} The circular shift held its size, at 3.3–4.2\%, as did the surrogates; Mader's binomial over time points, built for independent prediction points, rejected in 38–41\% of cohorts. At strength 0.3 its power was 65\%, against 60\% to 62\% for the other valid tests and 22\% for STS: a modest advantage, in one condition (section S5, figure S3).

\textbf{E7 and E8 (post hoc).} On the study's own advisories (E7), neither the start-up thresholds nor the split at a seizure's end inflated the level (Table S3). In E8 both tests held their level for the advisory independent of the seizures (at most 5.1 ± 0.3\% of cohorts; Table S4). With clustered seizures, the pre-specified test of warnings rejected the history window in 98.9\% of cohorts and the post-ictal window in 4.8\%, while on eligible time the two were rejected alike, in 69.2\% and 71.9\%: the pre-specified verdict depends on what an advisory does in the ineligible windows, and neither test protects against clustering. With Poisson seizures neither test rejected a history advisory (at most 2.5\% of cohorts), against the design's expectation (section S5).

\subsection{CHB-MIT: the pre-specified analysis}

\textbf{The models.} The population model was near chance (pooled AUC 0.513, below the pre-declared 0.60); the patient-specific fallback reached a pooled test AUC of 0.748.

\begin{table}[htbp]
\setlength\belowcaptionskip{6pt}
\caption{CHB-MIT at the main operating point: the 66 test lead seizures of 22 cases, pooled, with chance levels weighted by seizures. The effect is $\mathrm{IoC}_{W}$ for the shared warning and RIoC for a low-risk state, with its 95\% interval from resampled cases. It is given under the pre-specified null (all time; p from 1,000 shifts, floor 0.001) and, post hoc, on eligible time (p from 20,000 shifts).}
\label{tab2}
\centering
\scriptsize
\setlength\tabcolsep{1.9pt}
\begin{tabular}{>{\raggedright\arraybackslash}p{65.1pt}>{\raggedright\arraybackslash}p{36.5pt}>{\raggedright\arraybackslash}p{20.3pt}>{\raggedright\arraybackslash}p{30.4pt}>{\raggedright\arraybackslash}p{56.8pt}>{\raggedright\arraybackslash}p{20.3pt}>{\raggedright\arraybackslash}p{34.6pt}>{\raggedright\arraybackslash}p{56.8pt}>{\raggedright\arraybackslash}p{34.6pt}}
\hline
State & Seizures & Rate & Chance, all time & Effect, all time [95\%~interval] & p, all time & Chance, eligible time & Effect, eligible time [95\%~interval] & p, eligible time \\
\hline
Warned (shared~warning) & 45 & 0.682 & 0.502 & +0.180 [+0.09,~+0.29] & 0.002 & 0.455 & +0.227 [+0.13,~+0.34] & 0.0002 \\
In low risk, B1 & 18 & 0.273 & 0.473 & +0.200 [+0.10,~+0.31] & 0.001 & 0.525 & +0.252 [+0.15,~+0.37] & < 0.0001 \\
In low risk, B2 & 13 & 0.197 & 0.406 & +0.209 [+0.10,~+0.30] & 0.001 & 0.444 & +0.247 [+0.14,~+0.35] & < 0.0001 \\
In low risk, P− & 11 & 0.167 & 0.362 & +0.195 [+0.08,~+0.29] & 0.001 & 0.393 & +0.226 [+0.10,~+0.34] & 0.0003 \\
\hline
\end{tabular}
\end{table}

\textbf{Warnings and low risk.} $\mathrm{IoC}_{W}$ is +0.180 against the shift null that its p-value tests and +0.208 against Snyder's level, 0.474, the level the plan named (the shift null's level was first computed on 16 November). The low-risk states of B1, B2 and P− each held fewer seizures than chance, and ``I don't know'' caught seizures only at the chance rate (section S8).

\textbf{How firm the effects are (post hoc).} Every effect stays positive with any one case left out (Table S5). \textbf{Disagreement and magnitude.} The pre-specified comparison at matched time in low risk found no difference between B2 and P− (Table S6, figure S4), but, post hoc, the ensemble proved too unanimous to test disagreement (section S7).

\subsection{The lead rule: chance on eligible time}

All of this section is post hoc. \textbf{The ineligible windows} are 15.9\% of the test time; the shared warning was lit in 0.655 of them and 0.518 of the eligible ones, so the pre-specified chance level overstated the chance of a warning and understated that of a seizure in low risk (Table 2). \textbf{The EEG advisories.} On eligible time each effect is larger (Table 2, figure 3; Tables S7–S10 give every operating point and lead gap).

\textbf{Seizure-history advisories.} Under the pre-specified null they get opposite verdicts (Table S11): the first falls far below chance ($\mathrm{IoC}_{W}$ −0.220), and the second seems to beat chance as clearly as the EEG advisories ($\mathrm{IoC}_{W}$ +0.212, $p$ = 0.0010). Both verdicts come from the ineligible windows; on eligible time both are at chance ($\mathrm{IoC}_{W}$ −0.054, $p$ = 0.83, and −0.013, $p$ = 0.62), at every operating point (Table S12); matched to B1 on eligible time, the second warned 26 of the 66 seizures, where B1 warned 45.

\begin{figure}[htbp]
\centering
\fitcaption{\textbf{The EEG advisories and the baselines without EEG under three nulls} (CHB-MIT, main operating point; post hoc). (a) $\mathrm{IoC}_{W}$, (b) RIoC, of the EEG advisories, the two seizure-history advisories and a clock. Open circles, the pre-specified null (all time); filled circles, eligible time; filled diamonds (EEG advisories only), eligible time with shifts within sixths of each test part; bars, 95\% intervals from resampled cases (EEG advisories only); vertical line, chance.}
\includegraphics[width=\textwidth,height=\figmaxheight,keepaspectratio]{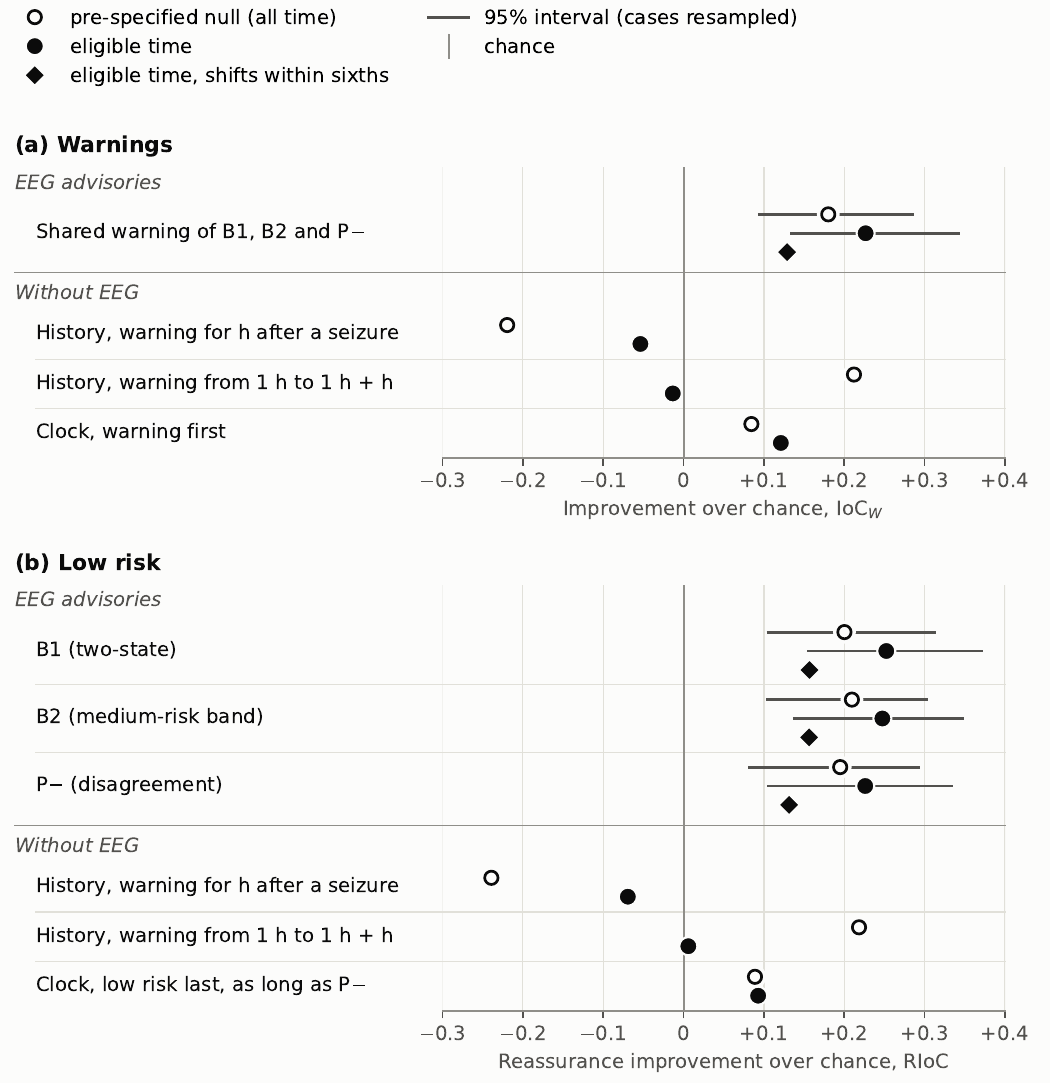}
\caption{\fitcaptiontext}
\label{fig3}
\end{figure}

\subsection{Position in the test part: a clock, and block-confined shifts}

All of this section is post hoc. \textbf{A trend, and a clock.} B1's time in warning fell along the test parts (0.72 in the first tenth, 0.34 and 0.45 in the last two), and 20 of the 66 decision windows lay in the first fifth. The warning clock warned 40 of the 66 seizures; its $\mathrm{IoC}_{W}$, +0.084 under the pre-specified null ($p$ = 0.071) and +0.121 on eligible time ($p$ = 0.025), is about half of the EEG advisories', and no paired test separates B1 from it (17 against 12 discordant seizures, $p$ = 0.23; Table S13). The low-risk clocks held 23 and 18 seizures in low risk against B2's 13 and P−'s 11 (RIoC +0.058 and +0.089 under the pre-specified null), a quarter to a half of the advisories' own; paired, B2 had fewer seizures in low risk than its clock ($p$ = 0.044, uncorrected) and P− not significantly fewer ($p$ = 0.11).

\textbf{Block-confined shifts.} Each effect fell as the blocks grew shorter, $\mathrm{IoC}_{W}$ from +0.180 to +0.092 with sixths, about half ($p$ = 0.025; Table S14). With both corrections, sixths on eligible time, $\mathrm{IoC}_{W}$ was +0.129 ($p$ = 0.0017) and RIoC +0.157, +0.156 and +0.131 for B1, B2 and P− ($p$ ≤ 0.0008; figure 3): still above chance. The trend needs no EEG information: test parts start at a seizure's end, on the training part's thresholds, after anti-seizure medication was withdrawn, so the seizure rate and time in warning can drift together.

\subsection{Robustness}

All these analyses are post hoc. The results held with lead gaps of 2 h and 4 h, at $\tau_{w0}$ = 10 and 15 min (P−'s RIoC most weakly, $p$ = 0.011 at 15 min), without the first 1 or 2 h of every test part (which does not remove the trend of section 3.4) and without the decision windows across a recording gap (Tables S15–S17). With every seizure counted (114 usable of 116), $\mathrm{IoC}_{W}$ was +0.174 and B1's RIoC +0.184 ($p$ ≤ 0.0007; Table S15), and over horizons of 15, 30 and 60 min the difference from chance stayed positive ($p$ ≤ 0.0065; Table S18).

\subsection{Lower times in warning}

Post hoc, $\theta_{W}$ was raised from the main operating point, in warning for 54\% of the test time (against 11–41\% in high risk in the first trial)~[\citenum{cook2013etal},\citenum{karoly2017etal}], to the running 85th to 99th percentiles, $\theta_{R}$ fixed, with Holm's correction over the six levels for each advisory and test (section S8, Tables S8 and S9). The warnings then beat chance only with 44–54\% of the time in warning; the low-risk states of B2 and P− did so at every level (Holm-adjusted $p$ ≤ 0.020), but as one risk score read at two thresholds. At the 99th percentile the warning is lit 8\% of the time, yet B2 and P− are out of low risk for 49\% and 57\% of it, and over a 60-min horizon the result does not hold (0.825 and 0.746 of seizures with low risk in the hour before onset, against 0.873 and 0.818 by chance; $p$ = 0.13 and 0.069).

\subsection{A second dataset: Siena}

No claim rests on Siena. Its models were weak (pooled test AUC 0.350); the low-risk states of B2 and P− beat the pre-specified null (RIoC +0.273 and +0.230) but not at an intervention time of 10 min; and 51.3\% of its test time follows a seizure in the same file, where a rule without EEG that shows low risk just after a seizure reaches, post hoc, an RIoC of +0.326 under the same null (+0.159 on eligible time; section S11; Tables S19–S21).

\section{Discussion}

\textbf{What the statistics add.} RIoC applies to the complement of low risk the result that a sensorless forecaster's sensitivity equals its time under alarm~[\citenum{andrzejak2026etal}]: a modest step, whose conditions matter most.

\textbf{The lead rule belongs in the chance level.} Counting only lead seizures, a common practice~[\citenum{snyder2008etal},\citenum{karoly2017etal}], makes a randomization over all time misjudge any advisory that behaves differently after a seizure (section 3.3); tests of lead seizures belong on eligible time, or every seizure should be counted.

\textbf{What a rejection shows.} A rejection of either null shows that an advisory is coupled to the seizure times, not that the coupling comes from the EEG, let alone from a pre-ictal state, for low risk as for warnings. The lead rule can produce it without EEG, which eligible time removes; so can a trend along the record (section 3.4) and seizure clustering (E8). Two simple history advisories do not exhaust what seizure history can do: separating clustering from EEG information needs a chance level conditioned on the time since the last seizure, left as further work. Baselines without EEG belong beside every test against chance, as in forecasting from seizure diaries, where five models did not outperform a simple rule~[\citenum{chang2026etal}]; shifts within blocks, or by whole days in long recordings, are complementary nulls.

\textbf{Chance levels and the shift.} The exact form (1) differs from Snyder et al's formula negligibly here and at their own settings, so their results stand, but the chance device mattered (section 3.2): an improvement and its p-value should refer to the same chance level. \textbf{Disagreement, and the gate.} That this ensemble could not test disagreement says nothing about ensembles whose members disagree~[\citenum{li2023etal}].

\textbf{Limitations.} Scalp EEG, short inpatient recordings, few seizures; a retrospective, hypothesis-generating analysis of much-used public databases~[\citenum{kuhlmann2018betal}], most results post hoc, the eligible-time correction among them; a trend along the test parts (section 3.4); unrecorded seizures, after which a seizure counted as lead may not be, nor a window taken as eligible; a pre-specified definition that reads one window and counts lead seizures only; no chance level conditioned on seizure history; patient-specific models (the population model failed) from one model family, with one warning rule and a saturated ensemble; pooled seizure types (samples too small).

\section{Conclusion}

False reassurance by a three-state advisory has a per-seizure definition, a chance level and a pooled circular-shift test, with chance and shifts on eligible time. On CHB-MIT the pre-specified test put the warnings and the low-risk states of B1, B2 and P− above chance, at 54\% of the time in warning; post hoc, the effects were larger on eligible time, two seizure-history advisories were at chance there, a clock gave about half the warning effect, and +0.13 to +0.16 remained with shifts also confined to sixths. A rejection shows coupling with the seizure times, which the lead rule, a trend along the record or seizure clustering can produce without EEG; telling them apart needs baselines without EEG and a chance level conditioned on seizure history.

\section*{CRediT authorship contribution statement}

\textbf{Motahareh Abbasi:} Conceptualization, Data curation, Formal analysis, Investigation, Methodology, Project administration, Resources, Software, Supervision, Validation, Visualization, Writing – original draft, Writing – review \& editing. \textbf{Hamed Panjeh:} Conceptualization, Investigation, Project administration, Resources, Software, Supervision, Writing – review \& editing. \textbf{Paulo Lísias Salomão:} Conceptualization, Investigation, Methodology, Project administration, Resources, Supervision. \textbf{Antonio Carlos Endrigo:} Conceptualization, Investigation, Methodology, Project administration, Resources, Supervision.

\section*{Funding}

Hamed Panjeh was supported by the Coordenação de Aperfeiçoamento de Pessoal de Nível Superior - Brasil (CAPES) [Finance Code 001]. Motahareh Abbasi was supported by the Coordenação de Aperfeiçoamento de Pessoal de Nível Superior - Brasil (CAPES). The funders had no role in the study design, in the collection, analysis and interpretation of data, in the writing of the report, or in the decision to submit the article for publication.

\section*{Ethics statement}

This study is a secondary analysis of two public scalp EEG databases distributed by PhysioNet; no new data were collected. The CHB-MIT Scalp EEG Database was recorded at Children's Hospital Boston, and in its released files all protected health information has been replaced with surrogate information. The recordings of the Siena Scalp EEG Database were approved by the Ethical Committee of the University of Siena in accordance with the Declaration of Helsinki, and each patient gave written informed consent to the use of the data for scientific dissemination. Both databases are distributed in de-identified form under open licences that permit this use (Open Data Commons Attribution License v1.0 and Creative Commons Attribution 4.0 International). The authors had no contact with the participants, had no access to any identifying information and made no attempt to re-identify anyone. Because the study involved no interaction with human participants and only de-identified, publicly available data, it did not require review by an ethics committee, and none was sought.

\section*{Data and code availability}

\textbf{Data.} Both datasets are public on PhysioNet (CHB-MIT; Siena Scalp EEG). The data were streamed one file at a time, reduced to features and deleted.

\textbf{Code.} The code, with instructions to reproduce every result, will be deposited with a DOI on acceptance, and is available from the corresponding author during review. It recomputes the features, the models' outputs and the advisories from the two public databases.

\section*{Declaration of competing interest}

The authors declare no conflict of interest.

\section*{Acknowledgments}

Hamed Panjeh acknowledges the support from the Brazilian federal agency CAPES: this study was financed in part by the Coordenação de Aperfeiçoamento de Pessoal de Nível Superior - Brasil (CAPES) - Finance Code 001. Motahareh Abbasi acknowledges the support from the Brazilian federal agency CAPES (Coordenação de Aperfeiçoamento de Pessoal de Nível Superior - Brasil).

\end{document}